\documentclass[conference]{IEEEtran}
\IEEEoverridecommandlockouts
\usepackage{amsmath}
\usepackage[T1]{fontenc}
\usepackage{newtxtext,newtxmath}
\usepackage{graphicx}
\usepackage{booktabs}
\usepackage{array}
\usepackage{xcolor}
\usepackage{cite}
\usepackage{url}
\usepackage{xspace}
\newcommand{\sys}{MYCELIUM\xspace}
\usepackage{tikz}
\usetikzlibrary{positioning,arrows.meta,calc,fit,backgrounds,shapes.geometric}
\usepackage[hidelinks]{hyperref}
\newif\iffinal \finaltrue
\definecolor{resred}{rgb}{0.80,0.05,0.05}
\definecolor{devblue}{rgb}{0.05,0.25,0.75}
\definecolor{todoorange}{rgb}{0.85,0.45,0.0}
\newcommand{\defresult}[2]{\expandafter\def\csname rv-#1\endcsname{#2}}
\newcommand{\result}[2]{
  \expandafter\ifx\csname rv-#1\endcsname\relax
    \iffinal #2\else\textcolor{resred}{[#2]}\fi
  \else\csname rv-#1\endcsname\fi}
\newcommand{\TBD}[2][]{
  \expandafter\ifx\csname rv-#2\endcsname\relax
    \textcolor{resred}{[\if\relax\detokenize{#1}\relax{\scriptsize\ttfamily\detokenize{#2}}\else#1\fi]}
  \else\csname rv-#2\endcsname\fi}
\newcommand{\devnum}[1]{\iffinal #1\else\textcolor{devblue}{#1$^{\dagger}$}\fi}

\newcommand{\E}{\mathbb{E}}

\newcommand{\POS}{\mathrm{POS}}
\newcommand{\Vmiss}{V_{\mathrm{miss}}}

\defresult{d.ruler.rule.per1kci}{[+13.1, +15.4]}
\defresult{d.ruler.rule.per1ku}{14.2}
\defresult{d.ruler.rule.psites}{12}
\defresult{gl.ntrue}{350}
\defresult{gl.planner.found}{0.93}
\defresult{gl.transmit.found}{0.83}
\defresult{lora.d.connected31.per1ku}{28.7}
\defresult{lora.d.returnrule31.per1ku}{15.2}
\defresult{lora.d.rule40.n}{39}
\defresult{lora.d.rule40.per1kci}{[+0.2, +4.2]}
\defresult{lora.d.rule40.per1ku}{2.1}
\defresult{lora.rp.connected31.per1kci}{[$-$22.6, $-$6.0]}
\defresult{lora.rp.connected31.per1ku}{13.0}
\defresult{lora.rp.rule40.per1ku}{3.0}
\defresult{lora.rp.ruler31.n}{38}
\defresult{lora.rp.ruler31.per1k}{$-$0.1}
\defresult{lora.rp.ruler31.per1kci}{[$-$1.8, +1.5]}
\defresult{lost.rule}{0.46}
\defresult{lost.ruler}{0.70}
\defresult{n.seeds}{240}
\defresult{p.connected.31.per1ku}{21.1}
\defresult{p.connected.best.minu}{30.1}
\defresult{p.connected.best.per1ku}{21.1}
\defresult{p.mowunder.40.per1kb}{77}
\defresult{p.mowunder.best.minu}{75.7}
\defresult{p.mowunder.best.per1kb}{77}
\defresult{p.mowunder.best.per1ku}{50.4}
\defresult{p.mowunder.best.pseeds}{235}
\defresult{p.mowunder.best.psites}{12}
\defresult{p.rendezvous.best.minu}{7.5}
\defresult{p.rendezvous.best.per1ku}{5.5}
\defresult{p.returnrule.31.per1ku}{14.9}
\defresult{p.returnrule.best.per1kci}{[+0.1, +1.9]}
\defresult{p.returnrule.best.per1ku}{1.0}
\defresult{p.rule.40.minu}{2.3}
\defresult{p.rule.40.per1k}{$-$0.5}
\defresult{p.rule.40.per1kci}{[$-$1.2, +0.2]}
\defresult{per1k.greedyfleet}{58}
\defresult{per1k.mowunder}{67}
\defresult{per1k.rule}{113}
\defresult{per1k.ruledef}{93}
\defresult{per1k.ruler}{127}

\newcommand{\nm}[1]{\TBD{#1}}
\graphicspath{{./}}

\begin{document}

\title{MYCELIUM: Communication-Aware Rollout for GPS-Denied Drone Search Under the Canopy}

\author{\IEEEauthorblockN{Liam Kenji Bray}
\IEEEauthorblockA{Independent Researcher\\ liambray\_@outlook.com}
\and
\IEEEauthorblockN{Paxton Tran}
\IEEEauthorblockA{Independent Researcher\\ paxtont1234@gmail.com}}

\maketitle

\begin{abstract}
Drones that fly under dense canopy to see a lost person lose satellite navigation, and foliage
absorbs their radio, so searching and communicating become one decision. MYCELIUM (Mobile-relaYed Coordination of Explorers for Lost-person search In Under-canopy Missions) makes it for a team of
GPS-denied searchers among the trunks and relays above the canopy, minimising the time until the person is reliably
located and responders know. Until the first detection, the team learns only from misses, so a team plan's expected
cost has a closed form. This makes rollout over roles, which weighs each role switch against the current
roles, cheap enough to run in flight. On 12 held-out forests built from public
data, with the person possibly moving, \sys is expected to find and report the person in
\nm{per1k.ruler} of every thousand three-hour searches, against \nm{p.mowunder.best.per1kb} for the best lawnmower
sweep; it wins on every forest and reaches the sweep's three-hour total in about half an hour. It beats teams that
stay connected or meet on a schedule and is statistically level with the strongest four-searcher teams. After a weak
glimpse with no link, searching on is as good as any alternative tested; transmitting at once loses finds.
\end{abstract}

\begin{IEEEkeywords}
search and rescue, multi-robot planning, rollout, communication-aware planning, under-canopy flight, UAV
\end{IEEEkeywords}

\begin{figure*}[t]
\centering
\includegraphics[width=\textwidth]{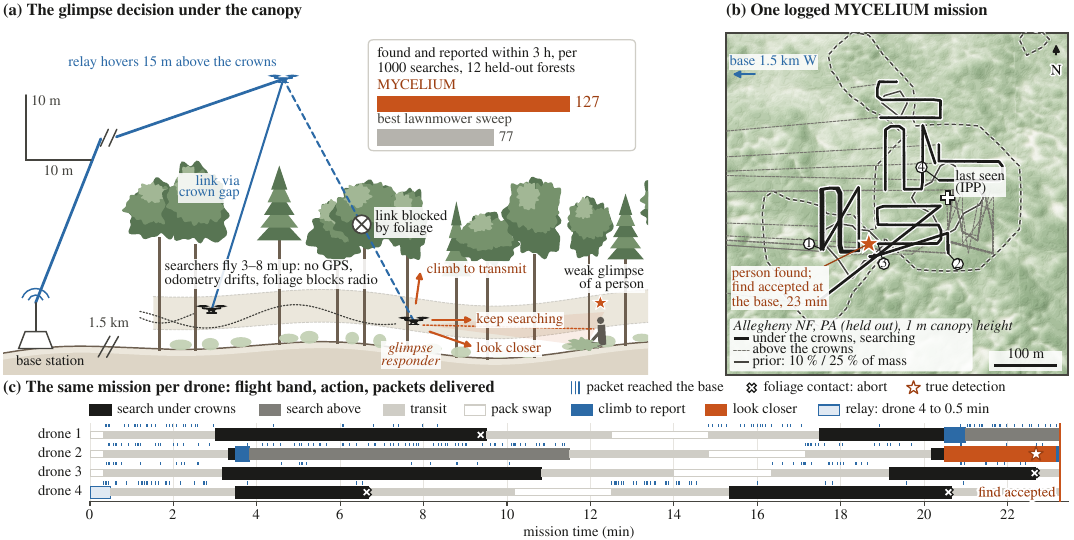}
\caption{\textbf{\sys decides which drones search under the crowns, which relay, and when to stay out of
contact.} (a)~The glimpse, to scale (drones and person drawn 4$\times$ size): searchers fly 3--8\,m above the ground among the trunks, where there is no GPS
and foliage blocks the link to the base; a relay above the crowns links whoever it can reach. A searcher that
glimpses a person can keep searching, look closer, or climb to transmit. (b)~One illustrative logged \sys mission on a held-out
forest (most three-hour missions find no one), over its 1\,m canopy height: drones search under the crowns (black) and transit above them (dashed); the
person is found and the find accepted at the base at 23\,min. (c)~The same mission per drone, from its logged plans:
flight band and action, packets that reached the base, and foliage contacts that sent a drone back to the base; drone 4
launched as the relay and rollout over roles made it a searcher at 0.5\,min. Inset in (a): over 12 held-out forests, \sys finds and reports the
person within 3\,h in \nm{per1k.ruler} of every 1000 searches, against \nm{p.mowunder.best.per1kb} for the best tuned
under-canopy lawnmower team.}
\label{fig:teaser}
\end{figure*}

\section{Introduction}
When drones search a closed forest for a missing person, searching and staying in contact become one decision.
Suppose one of two drones, flying a few metres above the ground between the trunks, catches a weak glimpse of a person
through the foliage while it has no link to anyone. It could slow down for a better view, climb to transmit, or keep the evidence and
search on; the right choice depends on how likely the glimpse is to be real, where
the other drone is, where the radio reaches, and how much forest is still unsearched. \sys makes these decisions for
the whole team (Fig.~\ref{fig:teaser}). Its name borrows from the fungal network that links a forest from beneath: its
searchers work under the canopy, and the team reshapes the relay links between them during the mission.

The decision is hard because flying under the canopy, one way to see a person in a closed forest, degrades navigation,
endurance and radio at once. From above, a single thermal frame through dense foliage finds about half of
the people that an occlusion-removing integrated view finds~\cite{schedl2021}, and visible-light detectors are nearly
blind through the crowns (Section~\ref{sec:det}). Below, satellite fixes degrade to metres of error or are lost, so the
drone navigates by lidar or visual--inertial odometry and its position drifts with distance~\cite{liu2022}. Its crash
risk grows steeply with speed~\cite{loquercio2021,karhunen2026}, and at 1.5--2\,m/s among the trunks it spends about
260\,J per metre, so one battery buys about 1.2\,km of path. Foliage adds up to about 26\,dB of loss at sub-GHz
frequencies~\cite{itu_p833}, and links near the forest floor measure about 12\,dB worse~\cite{bianco2023}, so a
searcher that sees the person may be unable to tell anyone.

The physics points to a split team in which contact is a decision, not a constraint held at all times or at
scheduled meetings. GPS-denied searchers work under the canopy and relays above it, so the searchers can reach the base, where a human reviews detections and responders are told. A searcher can stay silent over a promising
area, climb to report, or carry its evidence home; a relay can descend to search. The planner should optimise the time until the person is reliably located \emph{and} responders know, not
coverage or connectivity, and take risks when they pay.

The observation that makes this tractable is that, until the first detection, the team learns only from misses.
A drone that has seen nothing learns only ``not here'', so until then a deterministic team policy flies
the same route whatever the truth, and the expected time until responders know is a sum along that route: a closed
form, with delivery and review delay and priced risk, needing no simulation.

\sys uses this cost to choose roles in flight by rollout, a one-step lookahead that tries each alternative for the
next decision, follows a simple base policy afterwards, and keeps the cheapest. The base policy, an index rule, ranks search blocks by
the chance of a find against the time it costs. Every five minutes the base station asks whether any
drone is worth more as a searcher than as a relay, or the reverse, and changes roles only when the expected cost drops.
Because keeping the current roles is always a candidate, no role decision raises the model's estimated cost. A glimpse
responder on each searcher decides what to do with a detection it cannot yet report.

On 12 held-out forests built from public data, with the person possibly moving under closed canopy, \sys is expected
to find and report the person in \nm{per1k.ruler} of every thousand three-hour searches, against
\nm{p.mowunder.best.per1kb} for the best tuned under-canopy lawnmower team. It wins on every forest and reaches the
lawnmower's three-hour total in about half an hour. It beats teams that stay connected or meet on a schedule and is
statistically level with the strongest four-searcher teams. After a weak glimpse with no link, searching on is as
good as any alternative tested, while transmitting at once loses finds.

Pricing contact in the same expected time as search lets one planner adapt the team to its radio instead of
fixing one composition, and the cheap, traceable closed form is a natural teacher for a learned
policy (Section~\ref{sec:ongoing}). The paper makes four contributions.
\begin{enumerate}
\item \emph{A forest built from public data} (Section~\ref{sec:world}): real terrain and canopy, measured
under-canopy flight, replayed weather, a person detector fitted on public imagery, published human review, forest radio
links and a lost-person model, each checked against a public measurement where one exists.
\item \sys (Section~\ref{sec:planner}): the closed-form expected cost of a team plan,
rollout over roles, and the glimpse responder.
\item \emph{A held-out evaluation} (Sections~\ref{sec:eval}--\ref{sec:results}) on 12 forests, with \nm{n.seeds}
paired searches per policy and every baseline tuned with the same CMA-ES budget.
\item \emph{Where connection decisions matter} (Section~\ref{sec:mech}): the value of the role decision, the cost of
insisting on connection under a weak radio, and how a searcher should answer a glimpse it cannot report.
\end{enumerate}

\section{Related Work}\label{sec:related}
Search theory gives the foundation. Koopman's sweep width~\cite{koopman1980} and Stone's optimal allocation of
effort~\cite{stone1975,washburn2002} underlie search planning; the index rule that searches where posterior mass times
detection probability per unit cost is largest is the template of our base policy, and false positives and
verification are treated in~\cite{kress2008,chung2012}. Operational planning follows the IAMSAR manual~\cite{iamsar},
and the U.S. Coast Guard's planning system applies Bayesian search theory~\cite{kratzke2010}, as did the search for Air France
447~\cite{stone2014}. Lost-person behaviour is summarised in distance rings by subject category and
terrain~\cite{koester2008,twardy2006}, evaluated against real finds~\cite{sava2016}, and modelled as movement
strategies~\cite{hashimoto2022}. None of this work has a stochastic channel between the searcher and the people who
act on a find.

Multi-drone search with communication constraints is closer. Goodrich et al.\ established camera drones for
wilderness search~\cite{goodrich2008}. Hayat et al.\ and Yanmaz plan multi-drone search with relays that form a chain to
the base after a detection~\cite{hayat2017,yanmaz2023}. Connectivity-maintaining teams use relay
chains~\cite{varadharajan2020} or a hard connectivity constraint~\cite{ziavras2026}; periodic and recurrent
connectivity require rendezvous at set times or after events~\cite{hollinger2012,banfi2018}; PRoID returns to report
when the predicted rate of information delivery favours it~\cite{kim2026proid}. Decentralised tree search~\cite{best2019},
hierarchical subterranean communication~\cite{saboia2022} and learned implicit rendezvous~\cite{tan2024ir2} plan under intermittent
connectivity~\cite{amigoni2017}, and Tian et al.\ fly several drones under the forest canopy with intermittent links to
a ground station~\cite{tian2020}. We use the first three connection strategies as tuned baselines. To our knowledge no
prior planner treats under-canopy search with an above-canopy relay layer, role allocation between the two, and a
delivered, human-confirmed find as the objective.

Rollout improves any base policy by one-step lookahead with the base policy's cost-to-go~\cite{bertsekas2020book}.
Multiagent rollout optimises one agent at a time, so its cost grows linearly in the number of agents while the
improvement property is kept~\cite{bertsekas2021}; it has been extended to partial observability and imperfect
communication~\cite{bhattacharya2024} and distilled into neural base policies~\cite{garces2023}, in the spirit of
expert iteration~\cite{anthony2017}. Autonomous under-canopy flight has been shown with lidar
mapping~\cite{liu2022}, learned high-speed policies~\cite{loquercio2021}, micro-drone swarms~\cite{zhou2022} and lidar
quadrotors in boreal forest~\cite{karjalainen2025,karhunen2026}; airborne optical sectioning integrates many thermal
frames to see through foliage~\cite{schedl2020,schedl2021}. We take these as the components a searcher is built from.

\section{Problem}\label{sec:problem}
A mission starts when a team arrives at the initial planning point (IPP), where the person was last seen, at a real
forest site. The team is four drones of one 2\,kg quadrotor class specified from component datasheets (an embedded
GPU computer, a stereo camera, a lidar, an autopilot, a 640\,px thermal camera and a sub-GHz radio). Searchers fly under the
canopy at 3--8\,m above the ground and transit above it; relays hover 15\,m above the local canopy. The base station,
where one human operator reviews image chips and responders are told, sits at the IPP or 1.5\,km from it. Any drone
can be switched between searcher and relay. The reference team is three searchers and one relay (3+1); a team of four
searchers (4+0) is the alternative.

Let $T$ be the time at which a true detection, accepted by the human reviewer, reaches the base. With horizon
$H=3$\,h, drones lost $L$ and false dispatches $F$ (human-accepted false leads), the cost of a mission is
\begin{equation}\label{eq:cost}
C = \min(T,H) + \Vmiss\,\mathbf{1}[T>H] + c_L L + c_F F,
\end{equation}
with $\Vmiss = 24$\,h, $c_L=600$\,s per drone and $c_F=60$\,s per false dispatch. The miss charge makes the problem
well posed: without it, a team that never takes off would beat every policy, because flying risks drones and false
dispatches while finds are rare. Its value reflects that the wider operation finds a person still unfound on the scale of a
day, as survival falls after about 17\,h~\cite{adams2007}.

Real finds are rare within 3\,h, so the realized cost~\eqref{eq:cost} ranks policies slowly. We therefore score each
policy mainly on the probability that its search would have found the person and delivered an accepted find within
the horizon, its probability of success $\POS(H)$. Rather than count the rare finds of the one simulated person, we ask how likely every flown pass was to find a
person anywhere under the true prior, using the simulator's detection probability, and delay each such find by what it
would face before responders know (the link or the flight back to the base, the review queue and the reviewer's
recall). We report $\POS(H)$ as people found per 1000 searches, and count a forest or a search as won by the policy
with the higher $\POS(H)$. The expected cost $\bar C = \int_0^H(1-\POS(t))\,dt + \Vmiss(1-\POS(H)) + c_L L + c_F
F$, which is~\eqref{eq:cost} averaged over the person's position, summarises speed, misses and losses in one number.
Missions flown with a simulated person (\emph{real-subject} missions) check these measures.

\section{A Forest Built from Public Data}\label{sec:world}
The world is what makes the results believable, so every component that can change a result is taken from a public
source and checked against a public measurement where one exists (Table~\ref{tab:params}). No value comes from the author's own
flights.

\begin{table}[b]
\centering
\caption{World parameters that can change a planner decision, with their public sources. Values without a public
measurement are swept (range in brackets).}
\label{tab:params}
\footnotesize
\setlength{\tabcolsep}{2.5pt}
\begin{tabular}{@{}>{\raggedright\arraybackslash}p{0.27\columnwidth}>{\raggedright\arraybackslash}p{0.42\columnwidth}>{\raggedright\arraybackslash}p{0.27\columnwidth}@{}}
\toprule
parameter & value & source \\
\midrule
canopy height & 1\,m canopy height model & \cite{tolan2024} \\
stem density & Reineke rule, RD 0.5 / 0.95 & FIA plots~\cite{burrill2021fia,reineke1933} \\
safe speed & braking rule; median 3.8--4.3\,m/s & \cite{krishnan2020,karhunen2026} \\
hazard at 2\,m/s & $2\times10^{-3}$ per m, $\propto v^{2.32}$ & \cite{karhunen2026,loquercio2021} \\
odometry drift & 0.6\,\% of path & \cite{liu2022} \\
power, endurance & rotary-wing model; 14.5\,min hover & \cite{zeng2019}, datasheets \\
weather & ERA5 window per mission & \cite{hersbach2020,zippenfenig2023} \\
detector & logistic in pixels, visibility, blur & fitted~\cite{suo2023hituav,schedl2020,broyles2022} \\
persistent clutter & share 0.8 [0.5--0.95] & AOS tracks~\cite{schedl2020} \\
human review & 25\,s per chip, recall 0.69 & \cite{gotovac2020} \\
woodland loss & ITU-R P.833, max.\ 26.5\,dB & \cite{itu_p833} \\
near-ground penalty & 12.2\,dB, $\sigma$ 8.05\,dB & \cite{bianco2023} \\
burst outages & mean 3.3\,s [2--30\,s] & swept \\
subject prior & ISRID distance rings & \cite{koester2008,twardy2006} \\
subject motion & strategy mix, Tobler speed & \cite{hashimoto2022,tobler1993} \\
\bottomrule
\end{tabular}
\end{table}

\textit{Sites, canopy and trees.} Each site is a 10\,km$\times$10\,km tile around a real IPP in a U.S. national park or
forest, with 10\,m terrain from USGS 3DEP~\cite{usgs3dep}, a 1\,m canopy height model~\cite{tolan2024}, land
cover~\cite{zanaga2022} and mapped trails and water. Six forest sites were used for development and twelve further
sites in the same three forest classes are held out. Stem density follows Reineke's stand-density
rule~\cite{reineke1933,woodall2005} with relative density from Forest Inventory and Analysis plots near the
sites~\cite{burrill2021fia}, and trunks are a reproducible random field per cell. Under the canopy, trunks block lines
of sight and understorey attenuates them; from above, visibility is the crown gap fraction along the slant ray through
the 1\,m canopy, with a crown extinction fitted on the forests of the airborne optical sectioning (AOS)
dataset~\cite{schedl2020}. A new independent look needs at least 1\,m of camera travel or 5\,s, so repeated looks from
one spot are correlated and slowing down for a better view is a real choice.

\textit{Flight, risk and energy.} Safe speed obeys the rule that the visible free distance must cover the distance
travelled during the perception-to-action delay plus the braking distance~\cite{krishnan2020}, $v\,t_d + v^2/(2a) \le
d_{\mathrm{free}}$, with $d_{\mathrm{free}}$ the stem field's free path for the airframe's width, so dense stands force
slow flight. The crash-or-abort hazard per metre grows with stem density and as $v^{2.32}$, anchored on measured
boreal-forest flights~\cite{karhunen2026} and real-forest success rates at two speeds~\cite{loquercio2021}. Odometry
drift is 0.6\,\% of path~\cite{liu2022}, resets above the canopy where satellite navigation returns, and blurs the position of
every reported detection. Power follows a rotary-wing model~\cite{zeng2019} fitted to propulsion datasheets; each
drone has four packs and the base one charger port per drone, so a drone that lands with no charged pack waits.
Searchers therefore transit above the canopy and search under it.

\textit{Weather and thermal contrast.} Each mission replays a real window of hourly ERA5 reanalysis~\cite{hersbach2020}
at its site and season. Temperature, cloud, wind, sun and rain drive daylight (night removes the visible camera), the
flight envelope (high wind or rain recalls the team) and the thermal contrast of a clothed person~\cite{fanger1970};
from above, sunlit crowns add heat, so thermal contrast from the air is poor on many leaf-on days.

\textit{Detection, clutter and human review.}\label{sec:det} The per-look detection probability is a logistic model in
the log pixel count on the person, the visible fraction and motion blur, fitted per camera on public imagery
(Table~\ref{tab:det}). The thermal detector is a YOLO11s network~\cite{yolo11} fine-tuned on
HIT-UAV~\cite{suo2023hituav} and tested on other datasets~\cite{schedl2020,broyles2022}. Through forest canopy, thermal
recall per frame is 0.37, and visible-light detection from above the canopy is almost blind, so going under is the
only way to use the visible camera. A detection becomes an image chip only if it is hit again within the next 15
looks. On the AOS tracks almost every confirmed false alarm is a fixed object (a stump, rock or warm patch of ground)
that fires again whenever it is back in view, so the world contains persistent clutter: re-visiting a lead is not a
reliable way to reject a false alarm. Chips that reach the base enter one operator's queue at 25\,s per chip with
recall 0.69~\cite{gotovac2020}, ranked by a calibrated probability that the chip is the person.

\begin{table}[t]
\centering
\caption{Detector recall per frame on public imagery not used to train the network (threshold 0.25). FA: false alarms per frame.}
\label{tab:det}
\footnotesize
\begin{tabular}{@{}l@{\hspace{4pt}}l@{\hspace{4pt}}c@{\hspace{4pt}}c@{}}
\toprule
cam. & test set & recall [95\% CI] & FA \\
\midrule
IR & HIT-UAV, unseen flight days & 0.65 [0.53, 0.77] & 0.86 \\
IR & AOS open field & 0.88 [0.79, 0.96] & 0.88 \\
IR & AOS forest, through canopy & 0.37 [0.25, 0.48] & 0.131 \\
RGB & WiSARD under canopy & 0.72 & 0.057 \\
RGB & WiSARD above canopy, nadir & 0.07 & 0.013 \\
\bottomrule
\end{tabular}
\end{table}

\textit{Radio.} Path loss is free-space loss plus diffraction over the terrain profile~\cite{itu_p526} plus the
woodland excess loss of ITU-R P.833~\cite{itu_p833} for the foliage depth measured on the 1\,m canopy. A near-ground
penalty, log-normal shadowing and fading are fitted to measured body-to-drone links through a
forest~\cite{bianco2023}; on the geometry of those measurements the model's range is 652--690\,m against
589--676\,m measured. Radios come from datasheets: Wi-Fi HaLow (802.11ah, 915\,MHz)~\cite{mm8108} as the reference and
LoRa~\cite{sx1262} as the long-range, low-rate alternative, with all nodes sharing one channel. Packets are stored and
forwarded, so information reaches the base only through a connected chain.

\textit{The lost person.} The prior follows the distance rings of the International Search \& Rescue Incident Database (ISRID) for the subject category and terrain~\cite{koester2008}
with lognormal tails~\cite{twardy2006}, shaped by each site's trails and drainages. Against 193 real IPP-to-find
distances from Yosemite~\cite{doke2012,doherty2014}, the world's subjects lie within 500\,m and 1\,km of the IPP with
probability 0.14 and 0.29, against 0.10 and 0.23 in the data. A quarter of subjects have stopped when the search
starts~\cite{doherty2014}; the rest keep moving by a behaviour model for their category~\cite{hashimoto2022} at
terrain-dependent speed~\cite{tobler1993}.

\textit{Planner versus truth.} The planner never reads hidden simulator state (the person, true positions, link outcomes or
detection labels); it sees delivered packets and, while in contact, teammates' energy and progress. Its detection
model must still agree with what the simulator does, or it optimises the wrong world. A calibration harness
flies single passes at fixed offsets from a person and compares the simulator's probability of a confirmed true track
with the planner's probability of detection for that pass (Table~\ref{tab:calib}). The model agrees with the simulator within the 95\,\%
interval on every row, and the miss evidence the planner records is close to it.

\begin{table}[t]
\centering
\caption{The planner's detection model agrees with the simulator. One pass over forest cells, 400 passes per row,
good thermal contrast unless noted. Truth: simulator probability of a confirmed true track; model: the planner's
probability of detection; belief: the miss evidence the planner records for that pass (given only where the offset is
random). U(0, 45\,m): offset drawn uniformly from 0 to 45\,m.}
\label{tab:calib}
\footnotesize
\begin{tabular}{@{}llccc@{}}
\toprule
band & offset & truth $\pm$ 95\% & model & belief \\
\midrule
under & 0\,m & \devnum{1.000 $\pm$ 0.000} & \devnum{1.000} & -- \\
under & 5\,m & \devnum{0.970 $\pm$ 0.017} & \devnum{0.969} & -- \\
under & 10\,m & \devnum{0.603 $\pm$ 0.048} & \devnum{0.590} & -- \\
under & 20\,m & \devnum{0.043 $\pm$ 0.020} & \devnum{0.037} & -- \\
under & 10\,m, poor contrast & \devnum{0.507 $\pm$ 0.049} & \devnum{0.485} & -- \\
under & U(0, 45\,m) & \devnum{0.253 $\pm$ 0.043} & \devnum{0.238} & \devnum{0.296} \\
under & U(0, 45\,m), poor & \devnum{0.230 $\pm$ 0.041} & \devnum{0.223} & \devnum{0.233} \\
above & 0\,m & \devnum{0.427 $\pm$ 0.048} & \devnum{0.440} & -- \\
above & 5\,m & \devnum{0.427 $\pm$ 0.048} & \devnum{0.439} & -- \\
above & 10\,m & \devnum{0.130 $\pm$ 0.033} & \devnum{0.144} & -- \\
above & U(0, 20\,m) & \devnum{0.203 $\pm$ 0.039} & \devnum{0.194} & \devnum{0.222} \\
above & any, poor contrast & \devnum{$\le$ 0.005} & \devnum{$\le$ 0.004} & -- \\
\bottomrule
\end{tabular}

\end{table}

\section{\sys}\label{sec:planner}

\begin{figure*}[t]
\centering
\includegraphics[width=\textwidth]{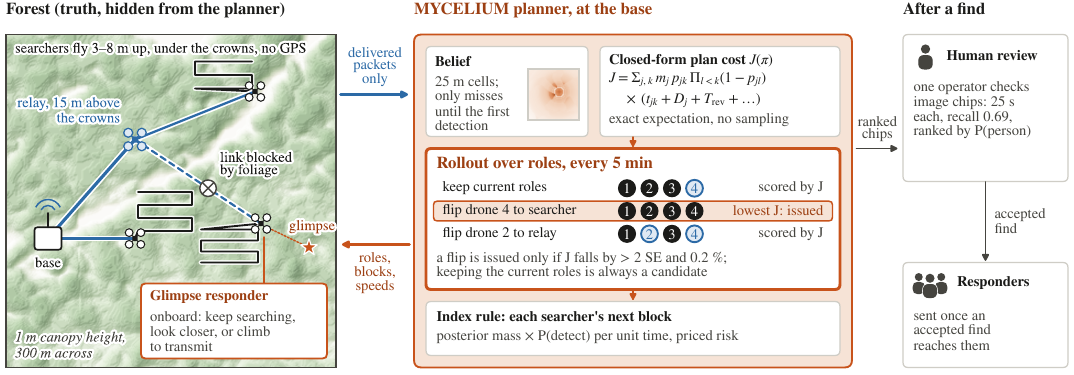}
\caption{\textbf{\sys decides who searches, who relays and what a glimpse is worth.} The simulator runs the
real site; only delivered packets reach the planner. The base prices each team plan in closed form, rollout over
roles keeps or flips one drone's role every five minutes, and the index rule picks search blocks; onboard each
searcher, the glimpse responder handles detections that cannot yet be reported. The base reviews chips and tells responders.
Left: a schematic of team roles and links drawn over a real 1\,m canopy-height tile (not a logged state); right of it,
rollout scores the current roles and each single flip by $J$ and issues the lowest.}
\label{fig:system}
\end{figure*}

Figure~\ref{fig:system} shows how the parts fit together. Each connected group of drones, and the base, holds a
posterior over the person's 25\,m cell, mixed over a stationary and a moving person. Every cell a drone flies past is
multiplied by one minus the planner's probability of detection for that pass, and groups exchange their logs of looks
when they reconnect, so no evidence is counted twice. A filter per teammate reads silence against the link model:
silence where a link was predicted is evidence that the teammate has failed; silence in a predicted radio shadow is
not.

Decisions are made per drone when its current action ends, a packet arrives, a link changes or a detection occurs.
\texttt{SEARCH} flies a lawnmower pattern over a 100\,m block, under or above the canopy, at a chosen speed;
\texttt{CONFIRM} re-flies a reported position from new viewpoints; \texttt{REPORT} climbs through a gap or flies to a
predicted link point; \texttt{RELAY} hovers above the canopy; \texttt{SWAP} returns for a pack. The base policy,
GreedyRate, is an index rule in the tradition of discrete search: it scores each block by posterior mass times
probability of detection divided by a power of the time to reach and search it plus a hazard price, discounts blocks
that teammates have claimed through the communication graph, and returns for a pack with a margin.

\subsection{The closed-form expected cost of a team plan}\label{sec:J}
Consider a deterministic team policy $\pi$ and the planning model: a stationary person with posterior $m_j$ over
100\,m blocks (the sum of their 25\,m cells), passes that detect with probability $p$ depending on block, band (under or
above the canopy), speed and conditions, a predicted delivery
delay $D_j$ from block $j$ (zero where a link is predicted, otherwise the climb and flight to a predicted link point or
the base), a review delay $T_{\mathrm{rev}}$ and reviewer recall $r$. Until the first detection the team's belief
changes only through misses, and these misses are the same in every world in which the person has not yet been found.
So the actions $\pi$ takes before the first detection do not depend on where the person is: they form one fixed list of
visits $(j,k)$ to block $j$, ending at time $t_{jk}$ with detection probability $p_{jk}$, and
\begin{multline}\label{eq:J}
J(\pi) = \sum_j m_j \sum_k p_{jk}\prod_{l<k}(1-p_{jl})\,
\big(t_{jk} + D_j + T_{\mathrm{rev}} + (1-r)V_{\mathrm{f}}\big)\\
 + P_{\mathrm{miss}}(H)\,\big(H + \Vmiss\big) + c_L\,\E_\pi[L].
\end{multline}
The first term sums, over every visit, the probability that this visit is the first to see the person times the time
at which responders would then know. $P_{\mathrm{miss}}(H)$ is the probability of no detection by the horizon,
$V_{\mathrm{f}}$ the delay after a rejected review, and $\E_\pi[L]$ the expected losses from the hazard along the
planned paths. Equation~\eqref{eq:J} is an exact expectation under the planning model and needs no sampling, so
competing team plans are compared on the same expected cost rather than on noisy simulations.

\subsection{Rollout over roles}\label{sec:roles}
The role decision is the one the architecture leaves open: whether a drone above the canopy is worth more as a link or
as another pair of eyes. Once every drone has reported in after launch, and then every five minutes, the base, using its latest record of each teammate's energy, flight band and progress
through its current block (the baselines see only which block each teammate has claimed), considers keeping the current roles or flipping one drone between relay and searcher. Each assignment is scored by~\eqref{eq:J} with the searchers on
the base policy, the relays hovering at the base policy's chosen relay position, and the delivery delays $D_j$ those relays imply.
Because the index rule responds sharply to small changes, each assignment is scored on four paired perturbations of the
teammates' next decision times, and the best single flip is issued only if it lowers the mean cost by more than two paired
standard errors and by 0.2\,\% of $J$. The current assignment is always a candidate, so no role decision raises the
estimated model cost: this is the cost-improvement property of rollout~\cite{bertsekas2021}, applied to each decision. Between role
decisions the base policy executes everything else. The same machinery can also choose every search block, one agent
at a time, which is textbook multiagent rollout; we evaluate it as \emph{block+role rollout}.

\subsection{Glimpse responder}
When a searcher holds a detection it cannot yet deliver, it chooses among (i)~continuing its plan and delivering at
the first predicted link on it, (ii)~transmitting from the cheapest point within 600\,m whose predicted link
probability is at least 0.7, and (iii)~re-flying the spot to confirm, then (i) or (ii). It minimises
$P(\text{true})\,\E[\text{time to actionable}\mid\text{true}] + (1-P(\text{true}))\,t_{\mathrm{lost}}$, where
$t_{\mathrm{lost}}$ is the search time a false lead costs, using its own predicted links and the transfer time of the chips it holds at the
predicted goodput (useful data rate). The base ranks chips for review by a calibrated probability that the chip is the person, and
a drone confirms a lead only when the expected gain in acceptance outweighs the search it gives up. Every policy uses the same detector, tracker and
review at the base; the connection rules handle held detections by their own rule instead of the responder.

\begin{figure*}[t]
\centering
\includegraphics[width=\textwidth]{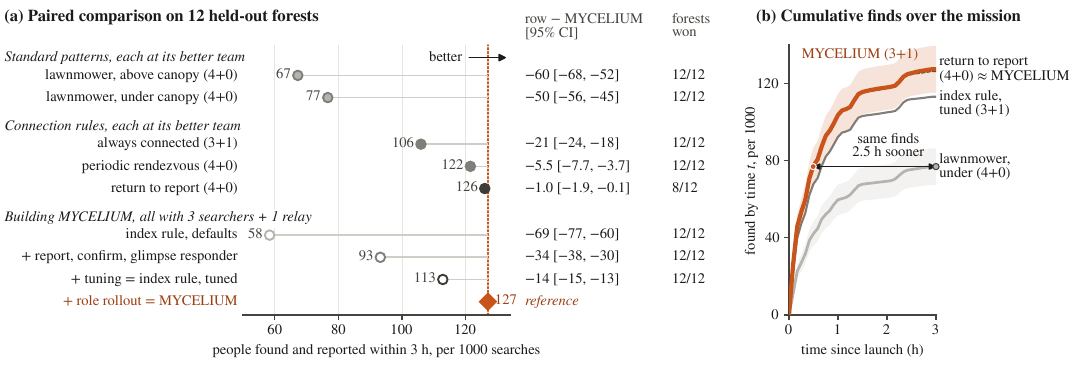}
\caption{\textbf{On 12 held-out forests, \sys finds more people than teams that stay connected or meet on a schedule,
and more people, sooner, than standard lawnmower sweeps.} (a)~People found and reported within 3\,h per 1000 searches (\nm{n.seeds} paired searches per
policy, Wi-Fi HaLow). Standard patterns and connection rules are shown at their better team composition; the lower group
builds \sys step by step with three searchers and one relay. Right: paired difference to \sys with 95\,\%
interval, and the number of forests on which \sys finds more. (b)~People found by time $t$ (shaded: 95\,\% band): \sys reaches the
under-canopy lawnmower's three-hour value after about 30 minutes.}
\label{fig:ladder}
\end{figure*}

\section{Evaluation}\label{sec:eval}
\textit{Policies.} \sys is rollout over roles around the tuned GreedyRate rule with the glimpse responder, flown
as a 3+1 team. Its comparators are named by what they do. Two \emph{lawnmowers} fly parallel-track sweeps, a standard pattern in the IAMSAR manual~\cite{iamsar}, under
or above the canopy over an expanding square around the IPP shared in equal areas among the searchers.
Three connection rules share GreedyRate's search machinery and add their own connection mechanism: \emph{always
connected} takes only blocks whose predicted link probability to the base or a relay chain exceeds a tuned threshold,
with relays re-placed along the chain~\cite{varadharajan2020,ziavras2026}; \emph{periodic rendezvous} restores
contact at a tuned interval~\cite{hollinger2012,banfi2018}; and \emph{return to report} climbs to a predicted link
point when the belief mass searched since the last contact makes it worthwhile~\cite{kim2026proid}. \sys, the index rule, the connection rules and the
under-canopy lawnmower are also flown with the LoRa radio and with perfect communication on fewer seeds; \sys and
every lawnmower, connection rule and index rule are also flown with a simulated person (real-subject missions); and in a
separate set of missions every weak true glimpse is replayed with each response from the same moment. We also run the
tuned index rule alone, with a fixed relay (3+1) and with four searchers (4+0), and block+role rollout. The lawnmowers,
the connection rules and the index rule are run with both team compositions, and each is compared at whichever suits
it best.

\textit{Equal tuning.} Every policy family was tuned by the CMA-ES evolution strategy~\cite{hansen2016} with the
same budget (8 generations of 13 candidates on 32 development seeds per generation) on an earlier version of
the world. On the final world, each index-rule family chose among the tuned parameter sets on one development batch
(all chose the same set), the connection rules' own parameters were re-swept one at a time, and the lawnmowers' width
and spacing were set on a small grid after a further CMA-ES re-tune. Rollout over roles adds no tuned parameters; its constants (period,
perturbations, thresholds) were set by hand on development runs.

\textit{Held-out forests and paired seeds.} All reported numbers come from 12 held-out forest sites in two sets of six
and from seeds declared in advance and run once after the planner's final version was fixed. No planner or parameter
was chosen on either set; set A was evaluated by an earlier version of this project on an older world, and set B was
untouched apart from three trial missions on one site. Each policy
flies the same \nm{n.seeds} missions (same site, subject, weather window and random streams), with the base at the IPP
for half of them and 1.5\,km away for the rest. Differences are paired, with 95\,\% bootstrap intervals over seeds; on the
expected cost, every comparison with the lawnmowers and the always-connected rule also holds under a bootstrap over
forests and in each set of six alone. The LoRa batch was sized at 48 seeds before any held-out result was read, and a
hard compute stop left 36--48 completed per policy, compared on the seeds both policies completed; the real-subject
batch was cut from 60 to 36 seeds on cost after the main comparison had been read, and the glimpse study stopped at
\nm{gl.ntrue} of 1700 planned true glimpses. Between the planner's final version and the runs, only the batch
scripts' seed counts and order changed.

\section{Results on Held-Out Forests}\label{sec:results}

\begin{figure*}[t]
\centering
\includegraphics[width=\textwidth]{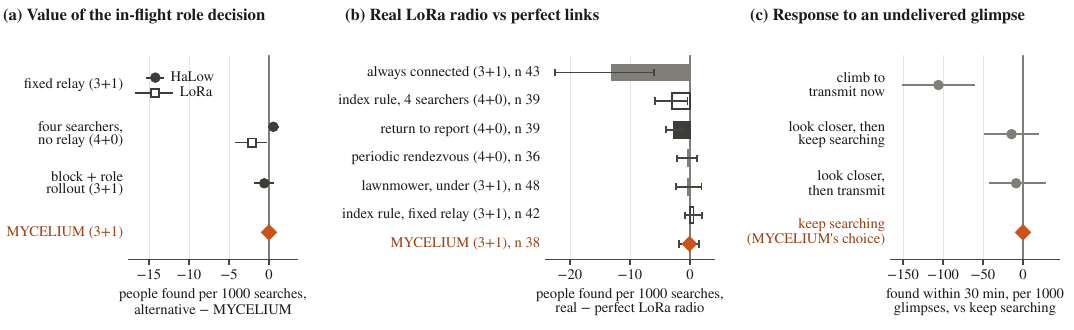}
\caption{\textbf{Who relays is decided during the mission, insisting on connection costs finds under a weak radio, and
after a glimpse keeping on searching is as good as any alternative tested.} (a)~Alternatives to \sys's role decision under Wi-Fi HaLow
(\nm{n.seeds} paired searches) and LoRa (\nm{lora.d.rule40.n}); negative means fewer people found per 1000 searches than \sys.
(b)~What the real LoRa radio costs each policy against perfect communication (36--48 paired searches per policy).
(c)~After a weak true glimpse (\nm{gl.ntrue} glimpses on held-out forests), people found within 30\,min per 1000
glimpses for each response, against keeping on searching, which finds the person within 30\,min in
\nm{gl.planner.found} of glimpses.}
\label{fig:mech}
\end{figure*}

\subsection{\sys against field practice and connection rules}
The measure is the probability that the team finds the person and an accepted find reaches responders within three
hours. Absolute values are low by design: the person may be anywhere in a 10\,km tile and may still be moving, the canopy
is closed, and a battery buys about 1.2\,km of under-canopy path. \sys finds and reports
the person in \nm{per1k.ruler} of 1000 searches (Fig.~\ref{fig:ladder}a). A tuned under-canopy lawnmower, the closest
analogue of field practice, reaches \nm{per1k.mowunder} with the same 3+1 team and \nm{p.mowunder.40.per1kb} with four
searchers. \sys finds \nm{p.mowunder.best.per1ku} more people
per 1000 searches than the lawnmower's better team, more on all \nm{p.mowunder.best.psites} forests and in
\nm{p.mowunder.best.pseeds} of \nm{n.seeds} paired searches. Its finds also come earlier: it reaches the lawnmower's
three-hour total after about half an hour (Fig.~\ref{fig:ladder}b).

The lower group of Fig.~\ref{fig:ladder}a shows where the gain comes from. The index rule at its default settings,
which already searches where the posterior mass is high, finds \nm{per1k.greedyfleet} per 1000, no more than a tuned
lawnmower. The largest step is detection-aware search, which acts on what the detector reports: with reporting, lead confirmation and the glimpse responder it
finds \nm{per1k.ruledef}. Tuning raises this to \nm{per1k.rule}, and rollout over roles adds \nm{d.ruler.rule.per1ku}
\nm{d.ruler.rule.per1kci} on top of the tuned rule, on all \nm{d.ruler.rule.psites} forests. Block+role rollout, which
also chooses every search block by the closed form, adds nothing beyond roles (Fig.~\ref{fig:mech}a).

Against connection rules, \sys finds \nm{p.connected.best.per1ku} more people per 1000 searches than the team that
always stays connected and \nm{p.rendezvous.best.per1ku} more than periodic rendezvous, each at its better
composition. The strongest baselines fly four searchers and no relay. \sys finds about as many people as return to
report flown that way (\nm{p.returnrule.best.per1ku} more per 1000, \nm{p.returnrule.best.per1kci} over seeds, not
separated in either set alone) at equal expected cost, and about as many as the tuned index rule with four searchers
(Section~\ref{sec:mech}), which finds more on 9 of 12 forests and whose expected cost is \nm{p.rule.40.minu}\,min
lower [0.2, 4.4], a difference that a bootstrap over forests does not separate. When the connection rules fly
\sys's 3+1 team, \sys finds \nm{p.returnrule.31.per1ku} to \nm{p.connected.31.per1ku} more than each of
them. On the expected cost $\bar C$ the picture is the same: \sys is \nm{p.mowunder.best.minu}\,min lower than
the lawnmower's better team, \nm{p.connected.best.minu} and \nm{p.rendezvous.best.minu}\,min lower than always
connected and periodic rendezvous, equal to return to report, and \nm{p.rule.40.minu}\,min above the four-searcher
index rule; we lead with $\POS(H)$ because it isolates finding the person. \sys also takes more risk, which the
objective prices: it loses \nm{lost.ruler} drones per three-hour mission against \nm{lost.rule} for the tuned index
rule with a fixed relay. On missions with a real subject (30--36 per policy), finds are too rare for any pair of
policies to separate (find rates 0.03--0.14, with \sys at 0.09), which is why the integrated probability is the
primary measure.

\section{Where Connection Decisions Matter}\label{sec:mech}

\textit{What the role decision is worth.} Keeping a relay above the canopy for the whole mission finds
\nm{d.ruler.rule.per1ku} fewer people per 1000 searches than \sys (Fig.~\ref{fig:mech}a). Under Wi-Fi HaLow with
15-minute packs a relay adds little: a team that flies four searchers from the start finds about as many people as
\sys (\sys \nm{p.rule.40.per1k} per 1000, \nm{p.rule.40.per1kci}); \sys, which starts with a relay,
can match it because its role decision can turn the relay into a fourth searcher when that is worth more. Under LoRa, whose links reach
further but carry less, \sys's 3+1 team finds \nm{lora.d.rule40.per1ku} more people per 1000 than four
searchers \nm{lora.d.rule40.per1kci} (\nm{lora.d.rule40.n} paired searches), with an expected cost not separated from theirs, and
\nm{lora.d.returnrule31.per1ku} to \nm{lora.d.connected31.per1ku} more than every connection rule at the same team.
The role decision adapts the team to the radio instead of fixing one composition for all conditions.

\textit{What insisting on connection costs.} Replacing perfect communication by the real LoRa radio costs the
always-connected team \nm{lora.rp.connected31.per1ku} people per 1000 searches \nm{lora.rp.connected31.per1kci}
(Fig.~\ref{fig:mech}b), consistent with its link constraint binding under the weaker radio. For \sys no loss is detectable
(\nm{lora.rp.ruler31.per1k} per 1000, \nm{lora.rp.ruler31.per1kci}, \nm{lora.rp.ruler31.n} paired searches).
Teams without a relay lose a little (the index rule with four searchers, \nm{lora.rp.rule40.per1ku} per 1000), which
is where a relay earns its place.

\textit{After the glimpse.} The opening scene has an answer. For \nm{gl.ntrue} weak true glimpses on held-out forests,
each replayed with every response from the same moment, the glimpse responder chose to keep searching in 342 of them and
deliver the find at the next predicted link, the same choice as its base rule. It found and reported the person within 30\,min with probability
\nm{gl.planner.found} (Fig.~\ref{fig:mech}c). Flying off at once to transmit lowered this to \nm{gl.transmit.found}
and, where both found the person, delayed the find by 120\,s on average [73, 167]; confirming first
changed little. Keeping on searching was as good as any alternative tested: the searcher with the weak glimpse
should usually stay where the person probably is and let the next link carry the news.

\section{Limitations}\label{sec:limits}
The results come from simulation, with every component built from public data and checked against public
measurements rather than from flights of this system. The detector in the loop is a fitted model of public imagery,
not a network run on rendered images. The forests are temperate, in leaf-on and leaf-off seasons; snow, mountain and
waterway environments are not claimed. Human review uses one operator with published speed and recall. Two radio
quantities without a public under-canopy measurement are set conservatively: burst outages (duration, frequency and
depth swept, with no effect on outcomes) and a single shared channel. The LoRa and glimpse results rest on smaller samples than the main comparison, and \sys's expected cost is
slightly above that of the best four-searcher team under Wi-Fi HaLow.

\section{Ongoing Work}\label{sec:ongoing}
Four designed next steps complete the vision behind \sys. \emph{Learning from an exact expert:} because the closed
form makes rollout cheap and its decisions traceable, it is a natural teacher; we are distilling its role and search
decisions into a learned policy by expert iteration, so that a network makes them in one forward pass and can extend to
decisions the closed form does not cover, such as speed inside a search block. \emph{Computer vision in the loop:} key
missions will be re-run with images rendered in a 3-D forest and the real detector, replacing the fitted detection model.
\emph{Larger fleets, perching relays and a remote base:} longer-endurance airframes, a base 3\,km away and perching
anchor drones are where links should bind more strongly, and where the role decision should matter most.
\emph{Prior mismatch:} searching with the wrong lost-person category tests how the plan degrades when the profile is
wrong.

\section{Conclusion}
Finding a person in a forest means flying under the trees, without GPS and with radio that foliage absorbs. Because a
team's belief changes only through misses until the first detection, the expected time to an actionable find of a team
plan has a closed form, and \sys uses it to decide during the mission who searches and who relays. On 12 held-out
forests built from public data, it finds and reports more people than field-practice sweeps on every forest, beats
teams that stay connected or meet on a schedule, is statistically level with the strongest tuned four-searcher teams, and adapts the team to the radio. After a weak
glimpse, keeping on searching and reporting at the next link is as good as any alternative tested.

\end{document}